\pdfoutput=1
\documentclass[letterpaper]{article}
\usepackage[preprint]{aaai2027}
\copyrighttext{Preprint. Accepted to AAAI 2027.}
\usepackage[hyphens]{url}
\usepackage{graphicx}
\usepackage{natbib}
\usepackage{caption}
\usepackage{booktabs}
\usepackage{multirow}

\title{From In-Distribution to Out-of-Distribution: Rethinking Inference and
RoPE in World-Action Models}
\author{
    Jiahao Li\equalcontrib,
    Tinghe Ding\equalcontrib,
    He Wang\corresponding
}
\affiliations{
    Ant Group\\
    \{jiahao.ljh, tinghe.dth, he.wang\}@antgroup.com
}

\begin{document}

\maketitle

\begin{abstract}
World-action models couple visual prediction and action generation through
mixed video--action attention. We study two design choices governing this
interaction: visual-token visibility and action-side positional encoding.
Comparing the action-only, joint denoising (Joint), and inverse dynamics (IDM)
training--inference conditioning paradigms, we find that access to noisy or
denoised future tokens improves OOD robustness over observation-only
conditioning. Matched
masking and Gaussian future-value corruption further cause all evaluated
future-aware variants to collapse when future-token access is blocked or
replaced by noise, while removing direct observation access largely preserves
performance. Together, these results establish functional dependence on
predicted futures and their learned value representations under distribution
shift. Beyond which visual tokens are visible, this reliance on spatiotemporal
context makes positional alignment between action queries and the 3D video grid
critical. Yet heterogeneous 1D action and 3D video RoPE does not guarantee
cross-modal relative-position equivariance, motivating 3D Action RoPE in a
shared rotary basis. By reshaping spatial attention over visual tokens,
properly aligned 3D Action RoPE outperforms 1D RoPE in both Joint and IDM,
achieving success rates of up to 99.0\% on LIBERO, 70.6\% on LIBERO-Plus, and
92.3\% on RoboTwin 2.0.
\end{abstract}


\section{Introduction}
World-action models (WAMs) augment action generation with explicit modeling of
future visual dynamics, coupling video and action representations within a
unified generative framework. They connect a long line of latent world models
for planning and imagined control
\citep{DBLP:conf/nips/HaS18,DBLP:conf/iclr/HafnerLB020,
DBLP:journals/nature/HafnerPBL25,DBLP:journals/corr/abs-2310-16828}
with recent robot policies that generate action sequences directly from visual
and language context
\citep{DBLP:conf/rss/ChiFDXCBS23,DBLP:journals/corr/abs-2304-13705,
DBLP:conf/rss/BrohanBCCDFGHHH23,DBLP:conf/corl/ZitkovichYXXXXW23,
DBLP:conf/rss/GhoshWPBMDHK0LT24,DBLP:conf/corl/KimPKXB0RFSVKBT24,
DBLP:journals/corr/abs-2410-24164}. In many recent WAM designs, the critical
computation is therefore not only how video and action streams are
parameterized, but how action tokens attend to visual tokens inside mixed
self-attention. We argue that this attention design space has two central axes.
The first is visual-token visibility: which visual tokens are available to each
action token during action generation. The second is action-side positional
encoding: how positional information shapes the inductive bias for attending to
the spatiotemporal organization of visual tokens.

Visual-token visibility is commonly instantiated by three conditioning
paradigms \citep{yuan2026fastwamworldactionmodels} (referred to as inference
modes in Fast-WAM, though each requires matched training and evaluation). In the
action-only paradigm, the action stream conditions on the observation frame
\citep{DBLP:journals/corr/abs-2504-02792}.
In the Joint paradigm, actions and video are denoised together, so action tokens
can attend to noisy future visual tokens
\citep{DBLP:journals/corr/abs-2512-13030,ye2026worldactionmodelszeroshot}. In
the inverse-dynamics (IDM) paradigm,
actions are predicted after video denoising and can attend to denoised future
visual tokens \citep{li2026causalworldmodelingrobot}. We use ``Joint'' as the
name of this joint denoising paradigm, and refer to these three designs
collectively as WAM conditioning paradigms (or simply paradigms). Prior Fast-WAM
results suggest that these paradigms behave similarly when initialized from
pretrained Wan2.2 without embodied pretraining and evaluated under i.i.d.\
settings \citep{yuan2026fastwamworldactionmodels}. However, their
out-of-distribution (OOD) behavior remains under-explored: under distribution
shift, the choice between observation-only context, noisy-future context, and
denoised-future context may matter more than standard i.i.d.\ benchmarks reveal.

Another under-explored aspect is cross-modal positional encoding. Recent WAMs
commonly combine 3D rotary position embedding (RoPE)
\citep{DBLP:journals/ijon/SuALPBL24} for visual tokens with a separate 1D RoPE
for action tokens. We show that heterogeneous 1D--3D RoPE does not guarantee
cross-modal relative-position equivariance. However, embedding 1D action chunks
into a shared 3D \((t,h,w)\) rotary basis leaves their spatial coordinates
underspecified, creating a trade-off in cross-modal spatial priors: a
temporal-only assignment \((t,0,0)\) isolates temporal alignment at a fixed
spatial origin, whereas an all-axis assignment \((t,t,t)\) utilizes all rotary
subspaces for action ordering but injects step-dependent spatial phases across
the visual grid. Whether such step-coupled spatial priors aid visual readout or
become brittle under distribution shift depends on how each conditioning
paradigm consumes predicted future visual tokens.

\begin{figure*}[t]
\centering
\includegraphics[width=0.94\textwidth]{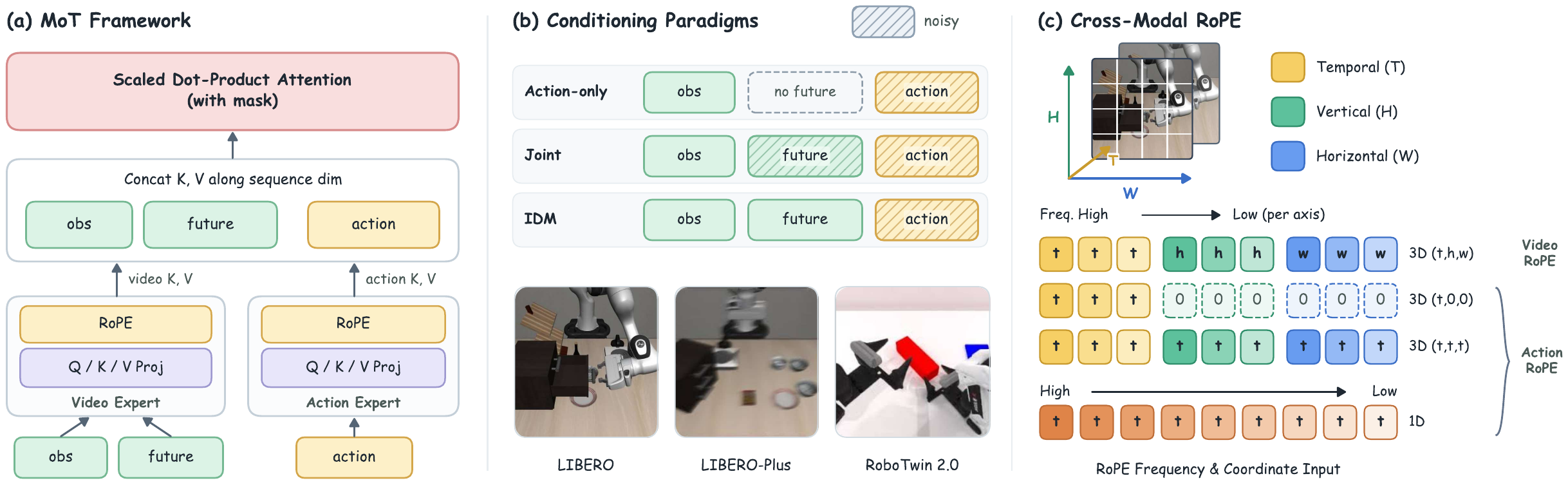}
\caption{World-action model overview. (a) MoT experts project video and action
tokens before mixed masked attention. (b) Visual-token availability across the
Action-only, Joint, and IDM conditioning paradigms; hatching denotes noisy
tokens being denoised. (c) Video 3D \((t,h,w)\) RoPE and the compared Action
RoPE layouts—temporal-only 3D \((t,0,0)\), all-axis 3D \((t,t,t)\), and
standard 1D—showing channel frequency bases (color) and coordinate inputs.}
\label{fig:framework}
\end{figure*}

Across the three benchmarks, future visual context yields its clearest gains
under OOD shifts, whereas the effect of Action RoPE is both paradigm- and
distribution-dependent. Figure~\ref{fig:framework} illustrates these two design
axes within a shared WAM architecture; below, we summarize our main findings:
\begin{itemize}
  \item \textbf{Future-aware conditioning under distribution shift.} Through a
  matched comparison of Action-only, Joint, and IDM paradigms, we show that
  access to noisy or denoised future tokens substantially improves zero-shot OOD
  robustness; test-time visibility masking and Gaussian value corruption further
  establish functional dependence on learned future representations.
  \item \textbf{Cross-modal 3D Action RoPE.} We show that pairing 1D action RoPE
  with 3D video RoPE does not guarantee cross-modal relative-position
  equivariance, and study two complementary 3D Action RoPE assignments in a
  shared rotary basis—temporal-only \((t,0,0)\) and all-axis
  \((t,t,t)\)—exposing a trade-off between isolated temporal alignment and
  step-coupled spatial priors.
  \item \textbf{Attention mechanism and benchmark performance.} Depthwise attention
  analysis shows that Action RoPE preserves frame-level budgets while reshaping
  spatial attention—aligning with why \((t,0,0)\) gives Joint its strongest OOD
  robustness whereas IDM stays stable across RoPEs—reaching up to 99.0\% on
  LIBERO, 70.6\% on LIBERO-Plus, and 92.3\% on RoboTwin 2.0.
\end{itemize}

\section{Related Work}
\subsection{Conditioning Paradigms in WAMs}
Existing WAMs adopt the action-only, Joint, or IDM conditioning paradigm
\citep{DBLP:journals/corr/abs-2504-02792,DBLP:journals/corr/abs-2512-13030,
li2026causalworldmodelingrobot,ye2026worldactionmodelszeroshot,
yuan2026fastwamworldactionmodels,
ye2026gigaworldpolicyefficientactioncenteredworldaction,
guo2026unified4dworldaction}. Fast-WAM compares these three paradigms (there
termed inference modes) within one model
family but finds similar performance on standard LIBERO and RoboTwin 2.0
\citep{yuan2026fastwamworldactionmodels}. A subsequent robustness study
evaluates only action-only Fast-WAM and otherwise compares separately trained
WAM families \citep{zhang2026worldactionmodelsgeneralize}, confounding
conditioning paradigm with architecture, training data, and pretraining. We
instead compare these three matched training--inference paradigms under i.i.d.
and OOD settings
to characterize how observation-only, noisy-future, and denoised-future
action--vision interactions affect policy performance.

\subsection{Position Encoding in WAMs and VLMs}
Recent WAMs predominantly pair 3D video RoPE with 1D action encoding
\citep{DBLP:journals/corr/abs-2512-13030,ye2026worldactionmodelszeroshot,
yuan2026fastwamworldactionmodels,
ye2026gigaworldpolicyefficientactioncenteredworldaction}. UWM instead uses
learned positional embeddings for its action, image, and register-token inputs
\citep{DBLP:journals/corr/abs-2504-02792}.
LingBot-VA and X-WAM default to temporal-only 3D action coordinates—effectively
\((t,-1,-1)\) in LingBot-VA's released implementation and \((t,0,0)\) in
X-WAM—without systematically analyzing this choice or comparing alternative 3D
coordinate assignments
\citep{li2026causalworldmodelingrobot,guo2026unified4dworldaction}. In VLMs,
multimodal RoPE provides an all-axis precedent by repeating a 1D text position
across all three rotary subspaces
\citep{DBLP:journals/corr/abs-2409-12191,DBLP:journals/corr/abs-2510-23095},
which has not been systematically evaluated for continuous action generation in
WAMs. Together, these observations motivate our unified comparison of standard
1D, temporal-only \((t,0,0)\), and all-axis \((t,t,t)\) Action RoPE in WAM mixed
attention.

\section{Method}
\subsection{Conditioning Paradigms and Visual-Token Visibility}

Figure~\ref{fig:framework}a shows the shared Fast-WAM backbone, in which MoT
experts project video and action tokens before mixed masked attention.
We first formalize the visual context available to action tokens under the
three conditioning paradigms studied in this paper. We use a common Fast-WAM
configuration with a 32-step action horizon
\citep{yuan2026fastwamworldactionmodels}. Including the initial observation
gives 33 image steps; sampling video every four steps gives nine pixel-space
frames, and the video VAE's temporal compression factor of four yields
\((9-1)/4+1=3\) latent frames. The first latent is the clean observation,
denoted obs, while the remaining two are the latent future frames to be
generated, denoted f1 and f2. Let \(V^{\mathrm{obs}}_0\) denote the visual
tokens from obs, \(V^{\mathrm{fut}}_\tau\) denote the combined tokens from f1
and f2 at denoising step \(\tau\), and \(\hat V^{\mathrm{fut}}_0\) denote
their denoised tokens predicted by the video stream. Let \(A_\tau\) be the
noisy action tokens currently being denoised. The key difference among
paradigms, summarized in Figure~\ref{fig:framework}b, is the visual set
\(\mathcal{C}_{\mathrm{vis}}\) visible to each action token:
\[
\begin{array}{ll}
\mbox{Action-only:} &
\mathcal{C}_{\mathrm{vis}} = \{V^{\mathrm{obs}}_0\}, \\
\mbox{Joint:} &
\mathcal{C}_{\mathrm{vis}} = \{V^{\mathrm{obs}}_0,
V^{\mathrm{fut}}_\tau\}, \\
\mbox{IDM:} &
\mathcal{C}_{\mathrm{vis}} = \{V^{\mathrm{obs}}_0,
\hat V^{\mathrm{fut}}_0\}.
\end{array}
\]
Thus, the action-only paradigm exposes action tokens only to clean observation
tokens and no future visual tokens. The Joint paradigm denoises future video and
actions together, so action tokens can attend to clean observation tokens and
the current noisy future-video tokens. The IDM paradigm is staged: the model first
denoises future video, then predicts actions while attending to clean
observation tokens and denoised future-video tokens.

\subsection{RoPE Preliminaries}
RoPE injects position by assigning different angular frequencies to pairs of
channels in a query or key vector \(x\in\mathbf{R}^{d}\)
\citep{DBLP:journals/ijon/SuALPBL24}. For channel pair \(j\) with frequency
\(\omega_j\), the representation at position \(p\) is rotated by the
position-dependent angle \(p\omega_j\):
\[
\begin{array}{l}
\mathrm{RoPE}(x,p)_{j}=R(p\omega_j)x_j,
\\[2pt]
R(\phi)=
\left[\begin{array}{rr}
\cos\phi & -\sin\phi\\
\sin\phi & \cos\phi
\end{array}\right].
\end{array}
\]
Applying the same frequency schedule to a query at position \(p\) and a key at
position \(s\) makes their dot product depend on a relative rotation:
\[
\left\langle \mathrm{RoPE}(q,p),
\mathrm{RoPE}(k,s)\right\rangle
=\sum_j q_j^{\top}R\!\left((s-p)\omega_j\right)k_j,
\]
because \(R(p\omega_j)^{\top}R(s\omega_j)=R((s-p)\omega_j)\). Thus, the
query--key product converts two absolute rotations into a function of their
relative positional offset. This property motivates the following analysis of
what happens when action and video tokens use different RoPE frequency bases.

\subsection{Cross-Modal RoPE Motivation}

Existing WAMs may combine a full-channel 1D RoPE for action tokens with an
axis-partitioned 3D RoPE for video tokens. Consequently, corresponding action
and video channel pairs generally use different frequencies. Let
\(\omega^a_j\) and \(\omega^v_j\) denote these frequencies for channel pair
\(j\), and let \(x_{\alpha(j)}\in\{t,h,w\}\) be the video coordinate assigned
to that pair. For action step \(i\), the cross-modal relative phase decomposes
as
\begin{equation}
x_{\alpha(j)}\omega^v_j-i\omega^a_j
=\omega^v_j\big(x_{\alpha(j)}-i\big)
+\big(\omega^v_j-\omega^a_j\big)i.
\label{eq:cross-modal-phase}
\end{equation}
The first term has the standard relative-position form. The second depends on
the absolute action index and disappears when the two streams share the same
frequency basis. Consequently, heterogeneous 1D--3D RoPE does not guarantee
cross-modal relative-position equivariance. Motivated by this structural
difference, we compare 1D, temporal-only \((t,0,0)\), and all-axis \((t,t,t)\)
Action RoPE under Wan2.2's 44/42/42 \((t,h,w)\) split (\(d=128\)).

\subsection{3D Action RoPE Variants}

We compare the default 1D action RoPE with 3D action RoPE variants that use the
same axis split and frequency construction as the video stream
(Figure~\ref{fig:framework}c):
\[
\begin{array}{l}
\mathrm{RoPE}_{a}^{3D}(i)
= [\mathrm{RoPE}_{t}(t_a(i)),
\mathrm{RoPE}_{h}(h_a(i)), \\
\qquad \mathrm{RoPE}_{w}(w_a(i))].
\end{array}
\]
We instantiate two variants. The all-axis \((t,t,t)\) variant sets
\((t_a(i),h_a(i),w_a(i))=(i,i,i)\), while the temporal-only
\((t,0,0)\) variant sets \((t_a(i),h_a(i),w_a(i))=(i,0,0)\). Both variants use all
three frequency segments of the video-style 3D RoPE for action tokens, without
claiming optimality over learned or scaled coordinates. The difference is how
the action coordinate is assigned: \((t,t,t)\) makes all three axes
step-dependent, while \((t,0,0)\) keeps only the temporal coordinate dynamic
and sets the two spatial coordinates to zero.

Examining intra- and cross-modal attention separately makes the trade-off
between utilizing all rotary subspaces and isolating temporal alignment
explicit. \textit{Intra-modal.} Video--video attention is unchanged. For an action query
at step \(i\) and key at step \(k\), \((t,t,t)\) gives
\((k-i,k-i,k-i)\), so all three rotary subspaces encode the relative action
step; \((t,0,0)\) gives \((k-i,0,0)\), restricting action--action positional
bias to the temporal subspace. \textit{Cross-modal.} For an action query at
\(i\) and video key at \((t,h,w)\), \((t,t,t)\) gives
\((t-i,h-i,w-i)\), making temporal and spatial phases action-step-dependent.
By contrast, \((t,0,0)\) gives \((t-i,h,w)\): video spatial coordinates remain
encoded, but all action steps share a fixed spatial anchor. Thus, \((t,0,0)\)
isolates temporal alignment cross-modally—removing step-dependent spatial
phases rather than video spatial information—while leaving spatial subspaces
unused for action ordering.

\section{Experiments}

\begin{figure*}[t]
\centering
\includegraphics[width=0.98\textwidth]{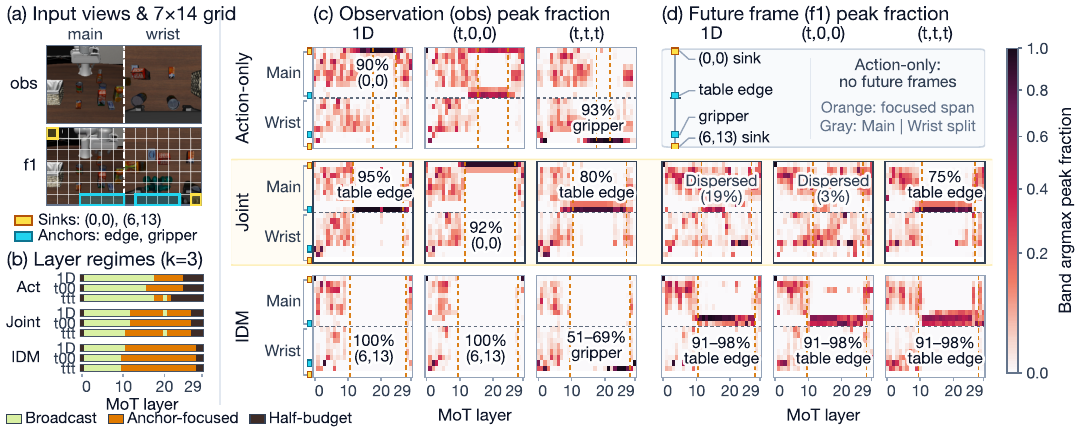}
\caption{Depthwise action-to-video attention across three WAM paradigms and
three Action RoPE variants. (a) Fixed-main and wrist views form the
\(7\times14\) grid; yellow and cyan mark positional sinks and content anchors.
(b) Ward-clustered (\(k=3\)) broadcast, anchor-focused, and half-budget layer
regimes across all nine configurations. (c--d) Per-layer argmax peak fraction
across 30 MoT layers and 18 view-ordered spatial bands (40 episodes, shared
power-law color scale; orange dashed lines mark the anchor-focused span) on
observation (\(\mathrm{obs}\)) and future (\(\mathrm{f1}\)) frames.}
\label{fig:layer-pattern}
\end{figure*}

\subsection{Benchmark Setup}

We evaluate on three robot manipulation benchmarks.

\paragraph{LIBERO.}
LIBERO contains four standard suites: Spatial, Object, Goal, and LIBERO-Long.
Following the standard protocol, each suite provides 500 expert demonstrations
over 10 tasks, and we report average success rate across the four suites
\citep{DBLP:journals/corr/abs-2306-03310}.

\paragraph{LIBERO-Plus.}
LIBERO-Plus builds on LIBERO but introduces stronger visual and layout
variations. Following prior work, we train on the original LIBERO
demonstrations only, without using the augmented LIBERO-Plus training data, and
evaluate the trained policies under the LIBERO-Plus protocol
\citep{fei2025liberoplusindepthrobustnessanalysis}.

\paragraph{RoboTwin 2.0.}
RoboTwin 2.0 is a large-scale simulated benchmark for bimanual manipulation. It
contains over 50 tasks with diverse layouts and scenes. Following the prior
multi-task setting, we train one policy for 30k steps using 2,500 clean and
25,000 heavily randomized trajectories, then report clean and randomized
success over 100 trials per task
\citep{chen2025robotwin,yuan2026fastwamworldactionmodels}.

\subsection{Model Setup}

We build on the public Fast-WAM implementation accompanying
\citet{yuan2026fastwamworldactionmodels}. All paradigms share the same backbone
capacity, pretrained Wan2.2 initialization, and video/action loss
formulations, and each paradigm--RoPE combination is trained separately and
evaluated with its corresponding inference procedure. All main-paper tables,
attention analyses, and test-time interventions follow a matched fixed-seed
training and evaluation protocol (seed 42); supplementary multi-seed runs on
LIBERO and LIBERO-Plus verify the stability of our main trends.

\subsection{Visual Attention across Paradigms and RoPE}

To understand how action queries read visual tokens in mixed attention, we
analyze attention maps across all nine paradigm--RoPE configurations on four
LIBERO suites (40 episodes, eight replans, ten denoising steps, and 30 layers).

\paragraph{Conditioning paradigm governs focused-lookup persistence.}
Ward clustering over the 270 layer samples (nine attention features each,
silhouette \(k=3\); Figure~\ref{fig:layer-pattern}b) reveals a shared depthwise
progression across all configurations: early \emph{broadcast} layers gather
global scene context, middle-to-late \emph{anchor-focused} layers perform
selective lookup at stable locations, and boundary \emph{half-budget} layers
(L0 and the final 2--5 layers) show no consistent spatial target. Conditioning
paradigm primarily sets how long selective lookup persists: Action-only stays
in broadcast longest and exits anchor-focused lookup earliest (by L21 under
\((t,t,t)\)), Joint maintains focused lookup across L11--26 (with a brief L20
broadcast recurrence for 1D and \((t,t,t)\)), and IDM enters earliest (L10--11)
and remains focused almost continuously through L27.

\paragraph{Action RoPE reshapes noisy-future anchoring in Joint, while IDM stays content-driven.}
On the \(7\times14\) fixed-main and moving-wrist grid
(Figure~\ref{fig:layer-pattern}a), focused peaks separate boundary positional
sinks—\((0,0)\) and \((6,13)\)—from content anchors at the static main-view
table edge and moving wrist-gripper workspace. Altering cross-modal phases
reorganizes \emph{where} queries land within the focused band
(Figure~\ref{fig:layer-pattern}c--d). Because \((t,0,0)\) collides with the
first grid coordinate, it creates a content-agnostic \((0,0)\) sink on
\(\mathrm{obs}\) (92\% of focused-band peaks in Joint vs.\ 95\% on the table
edge for 1D) while leaving noisy future \(\mathrm{f1}\) spatially dispersed
(3\% table-edge peaks, similar to 1D's 19\%). Conversely, \((t,t,t)\) places
action coordinates outside the grid and couples action steps into spatial
phases: it redirects \(\mathrm{obs}\) peaks toward wrist content in Action-only
(93\% vs.\ 90\% at \((0,0)\) for 1D) and late IDM layers (51--69\% in L21--26
vs.\ 100\% at \((6,13)\) under 1D/\((t,0,0)\)), and in Joint locks \emph{both}
\(\mathrm{obs}\) (80\%) and still-noisy \(\mathrm{f1}\) (75\%) onto the static
main-view table edge. By contrast, once \(\mathrm{f1}\) is already denoised in
IDM, all three RoPE variants track the same main-view bottom-edge content
(91--98\%).

\paragraph{Implication for distribution shift.}
Overall, conditioning paradigm controls visual availability and lookup duration,
whereas Action RoPE governs spatial anchoring—most acutely on noisy futures. In
Joint, \((t,t,t)\)'s static table-edge lock offers a convenient landmark under
fixed i.i.d.\ layouts, but risks spatial misalignment when camera viewpoints or
layouts shift, where \((t,0,0)\)'s content-agnostic \((0,0)\) sink and
dispersed noisy-future readout avoid overfitting to canonical grid coordinates.
We test this prediction from LIBERO to LIBERO-Plus next.

\subsection{From i.i.d. Performance to OOD Robustness}

We jointly analyze LIBERO and LIBERO-Plus to ask: first, how do the
action-only, Joint, and IDM paradigms differ from i.i.d.\ to OOD evaluation;
second, how does Action RoPE affect each paradigm across both settings?

\paragraph{LIBERO under stable visual structure.}

Table~\ref{tab:libero} reports LIBERO performance as an i.i.d.\ reference
point. Both future-aware paradigms outperform Action-only across all RoPE
variants, reaching up to 99.0 for Joint and 98.7 for IDM versus 97.6 for
Action-only. Near this ceiling, RoPE differences within Joint (98.5--99.0) and
IDM (98.0--98.7) remain within 0.7 pp—comparable to multi-seed variation (see
supplement)—with \((t,t,t)\) edging highest in both, whereas neither 3D variant
improves Action-only (96.2 and 96.6 vs.\ 97.6 for 1D). These trends align with
the attention fingerprints above as a mechanistic hypothesis: in Joint, action
queries read still-noisy future tokens, so \((t,t,t)\) may provide a useful
table-edge anchor under stable layouts; in IDM, \((t,t,t)\) shifts observation
attention away from the last-token sink toward wrist content while preserving
focused future readout; in the action-only paradigm, \((t,t,t)\) lowers mid-layer
concentration with no future stream to compensate.

\begin{table}[t]
\centering
\small
\setlength{\tabcolsep}{1.5pt}
\begin{tabular*}{\columnwidth}{@{\extracolsep{\fill}}llrrrrr@{}}
  \toprule
  Paradigm & RoPE & Spat. & Obj. & Goal & Long & Avg. \\
  \midrule
  \multicolumn{7}{l}{\textit{Prior policies}} \\
  \multicolumn{2}{l}{OpenVLA}    & 84.7 & 88.4 & 79.2 & 53.7 & 76.5 \\
  \multicolumn{2}{l}{$\pi_0$}    & 96.8 & 98.8 & 95.8 & 85.2 & 94.1 \\
  \multicolumn{2}{l}{$\pi_{0.5}$}& 98.8 & 98.2 & 98.0 & 92.4 & 96.9 \\
  \multicolumn{2}{l}{Motus}      & 96.8 & 99.8 & 96.6 & 97.6 & 97.7 \\
  \multicolumn{2}{l}{LingBot-VA} & 98.5 & 99.6 & 97.2 & \textbf{98.5} & 98.5 \\
  \midrule
  \multicolumn{7}{l}{\textit{Fast-WAM variants}} \\
  \multirow{3}{*}{Action}
    & 1D          & \underline{98.2} & \underline{\textbf{100.0}} & 97.0 & \underline{95.2} & \underline{97.6} \\
    & \((t,0,0)\) & 97.6 & 99.4  & 97.2 & 90.6 & 96.2 \\
    & \((t,t,t)\) & 97.0 & 99.8  & \underline{97.8} & 91.8 & 96.6 \\
  \addlinespace
  \multirow{3}{*}{Joint}
    & 1D          & \underline{\textbf{99.6}} & 99.4 & 98.2 & 96.8 & 98.5 \\
    & \((t,0,0)\) & 99.2 & \underline{99.6} & 98.0 & 97.0 & 98.5 \\
    & \((t,t,t)\) & \underline{\textbf{99.6}} & \underline{99.6} & \underline{\textbf{99.0}} & \underline{97.6} & \underline{\textbf{99.0}} \\
  \addlinespace
  \multirow{3}{*}{IDM}
    & 1D          & 98.8 & 97.8 & 97.8 & 97.6 & 98.0 \\
    & \((t,0,0)\) & 99.0 & 97.8 & \underline{98.6} & 97.2 & 98.1 \\
    & \((t,t,t)\) & \underline{99.2} & \underline{99.8} & 98.0 & \underline{97.8} & \underline{98.7} \\
  \bottomrule
\end{tabular*}
\caption{LIBERO success rates (\%). \textbf{Bold} marks the best overall score
in each column, and \underline{underline} marks the best score within each
Fast-WAM paradigm (ties both marked).}
\label{tab:libero}
\end{table}

\begin{table*}[t]
\centering
\small
\setlength{\tabcolsep}{7pt}
\begin{tabular}{@{}llrrrrrrr@{\hspace{16pt}}r@{}}
  \toprule
  Paradigm & RoPE & Camera & Robot & Language & Light & Background & Noise & Layout & Total \\
  \midrule
  \multicolumn{10}{@{}l}{\textit{Prior policies}} \\
  \multicolumn{2}{@{}l}{OpenVLA}         & 0.8  & 3.5  & 23.0 & 8.1  & 34.8 & 15.2 & 28.5 & 15.6 \\
  \multicolumn{2}{@{}l}{OpenVLA-OFT}     & 56.4 & 31.9 & 79.5 & 88.7 & 93.3 & 75.8 & 74.2 & 69.6 \\
  \multicolumn{2}{@{}l}{OpenVLA-OFT\_w}  & 10.4 & 38.7 & 70.5 & 76.8 & \textbf{93.6} & 49.9 & 69.9 & 55.8 \\
  \multicolumn{2}{@{}l}{NORA}            & 2.2  & 37.0 & 65.1 & 45.7 & 58.6 & 12.8 & 62.1 & 39.0 \\
  \multicolumn{2}{@{}l}{WorldVLA}        & 0.1  & 27.9 & 41.6 & 43.7 & 17.1 & 10.9 & 38.0 & 25.0 \\
  \multicolumn{2}{@{}l}{UniVLA}          & 1.8  & 46.2 & 69.6 & 69.0 & 81.0 & 21.2 & 31.9 & 42.9 \\
  \multicolumn{2}{@{}l}{$\pi_0$}         & 13.8 & 6.0  & 58.8 & 85.0 & 81.4 & \textbf{79.0} & 68.9 & 53.6 \\
  \multicolumn{2}{@{}l}{$\pi_0$-Fast}    & \textbf{65.1} & 21.6 & 61.0 & 73.2 & 73.2 & 74.4 & 68.8 & 61.6 \\
  \multicolumn{2}{@{}l}{RIPT-VLA}        & 55.2 & 31.2 & 77.6 & 88.4 & 91.6 & 73.5 & 74.2 & 68.4 \\
  \multicolumn{2}{@{}l}{OpenVLA-OFT\_m}  & 55.6 & 21.7 & 81.0 & 92.7 & 91.0 & 78.6 & 68.7 & 67.9 \\
  \midrule
  \multicolumn{10}{@{}l}{\textit{Fast-WAM variants}} \\
  \multirow{3}{*}{Action}
    & 1D          & \underline{30.0} & \underline{45.7} & \underline{71.6} & 82.5 & \underline{57.2} & \underline{52.6} & 64.6 & \underline{56.7} \\
    & \((t,0,0)\) & 22.3 & \underline{45.7} & 68.1 & \underline{83.7} & 53.3 & 51.0 & \underline{65.3} & 54.5 \\
    & \((t,t,t)\) & \underline{30.0} & 38.6 & 63.2 & 82.2 & 56.7 & 46.8 & 62.6 & 53.1 \\
  \addlinespace
  \multirow{3}{*}{Joint}
    & 1D          & 37.7 & \underline{\textbf{64.9}} & \underline{\textbf{93.1}} & 96.1 & \underline{58.7} & 55.7 & 77.1 & 68.4 \\
    & \((t,0,0)\) & \underline{46.8} & 64.5 & 92.6 & \underline{\textbf{96.2}} & 56.5 & \underline{60.5} & \underline{\textbf{80.9}} & \underline{\textbf{70.6}} \\
    & \((t,t,t)\) & 34.4 & 62.8 & 88.0 & 93.1 & 53.4 & 54.1 & 78.6 & 65.6 \\
  \addlinespace
  \multirow{3}{*}{IDM}
    & 1D          & 36.7 & 64.8 & 91.3 & \underline{91.6} & \underline{54.6} & 53.1 & \underline{79.9} & 67.0 \\
    & \((t,0,0)\) & 38.1 & \underline{\textbf{64.9}} & \underline{92.5} & 89.1 & 53.3 & \underline{54.6} & 78.6 & 66.8 \\
    & \((t,t,t)\) & \underline{41.1} & 64.5 & 92.3 & 90.0 & 53.9 & 54.3 & 79.3 & \underline{67.4} \\
  \bottomrule
\end{tabular}
\caption{LIBERO-Plus success rates (\%). Prior-policy results follow
\citet{fei2025liberoplusindepthrobustnessanalysis}. \textbf{Bold} marks the
best overall score in each column, and \underline{underline} marks the best
score within each Fast-WAM paradigm (ties both marked).}
\label{tab:libero-plus}
\end{table*}

\paragraph{OOD performance on LIBERO-Plus.}
Taking LIBERO as the i.i.d.\ reference, Table~\ref{tab:libero-plus} reveals two
clear OOD patterns on LIBERO-Plus. First, the conditioning paradigm matters
decisively under distribution shift: whereas the three paradigms lie within
about 1 pp on LIBERO, Joint and IDM with 1D RoPE reach 68.4 and 67.0 on
LIBERO-Plus, exceeding Action-only (56.7) by 11.7 and 10.3 points. Second,
Action RoPE exhibits sharp paradigm-dependent differentiation under shift. In
Joint, temporal-only \((t,0,0)\) reaches 70.6—surpassing 1D (68.4, +2.2 pp),
\((t,t,t)\) (65.6, +5.0 pp), and all prior policies—reversing Joint's i.i.d.\
preference for \((t,t,t)\). The largest gains appear on Camera (46.8 vs.\ 37.7
for 1D and 34.4 for \((t,t,t)\)), Noise (60.5 vs.\ 55.7 and 54.1), and Layout
(80.9 vs.\ 77.1 and 78.6), directly where perturbations disrupt fixed main-view
table-edge anchoring (Figure~\ref{fig:layer-pattern}c--d). By contrast, IDM
remains compact across RoPE choices (66.8--67.4), consistent with its stable
denoised-future readout, with \((t,t,t)\) edging highest overall (67.4) and on
Camera (41.1 vs.\ 36.7 for 1D); supplementary multi-seed runs confirm Joint's
consistent OOD preference for \((t,0,0)\) and positive 3D RoPE gains over 1D in
both future-aware paradigms. For Action-only, neither 3D variant improves over
1D (54.5 and 53.1 vs.\ 56.7). The OOD advantage of Joint and IDM suggests that
predicted futures are more than auxiliary outputs, yet separate checkpoints
cannot isolate test-time dependence on future visual tokens, which we test next.

\subsection{Does Action Generation Use the Imagined Future?}

We intervene on future-token access and content at test time using the trained
checkpoints from Table~\ref{tab:libero-plus} over the full 10,030-episode
LIBERO-Plus set. Following
Fast-WAM, video queries cannot attend to action tokens; our interventions
modify only action-query visibility or the future values read by the action
expert, leaving weights, RoPE, video-query visibility, and video denoising
fixed for identical inputs and seeds. First, \emph{mask obs} blocks action-query
keys from the observed frame, whereas \emph{mask future} blocks keys from the
predicted future frames. Second, to separate pathway presence from future
content, we apply \emph{Gaussian value corruption} (\(\lambda \in \{0.5, 0.9,
1.0\}\)), replacing only the future values read by the action expert with
\(v'_{\mathrm{fut}} = \sqrt{1-\lambda}\,v_{\mathrm{fut}} +
\sqrt{\lambda}\,\mathrm{RMS}(v_{\mathrm{fut}})\varepsilon\), where
\(\varepsilon \sim \mathcal{N}(0,I)\) is sampled per layer and
\(\mathrm{RMS}\) is computed per head, while keeping observation tokens,
future keys/RoPE, and future-token access intact.

Table~\ref{tab:visibility-intervention} reveals both strong pathway asymmetry
and sensitivity to future values. Future masking reduces the four base scores
from 65.6--70.6\% to 0.3--7.0\% (drops of 62.2--66.5 pp), whereas observation
masking retains 64.1--67.8\% (drops of 1.2--2.8 pp). Preserving future-token
access while corrupting future values causes monotonic degradation across all
four configurations: success drops from 60.3--63.8\% at \(\lambda=0.5\) to
32.5--35.3\% at \(\lambda=0.9\) and 0.1--1.2\% at \(\lambda=1.0\) (pure
Gaussian replacement).

\begin{table}[t]
\centering
\small
\setlength{\tabcolsep}{2.2pt}
\begin{tabular*}{\columnwidth}{@{\extracolsep{\fill}}llrrrrrr@{}}
  \toprule
  Paradigm & RoPE & Base & M.\ obs & M.\ fut & \(\lambda\)=0.5 & \(\lambda\)=0.9 & \(\lambda\)=1.0 \\
  \midrule
  \multirow{2}{*}{Joint}
    & \((t,0,0)\) & 70.6 & 67.8 & 7.0 & 63.8 & 34.5 & 0.7 \\
    & \((t,t,t)\) & 65.6 & 64.1 & 3.4 & 60.3 & 32.7 & 1.2 \\
  \addlinespace
  \multirow{2}{*}{IDM}
    & \((t,0,0)\) & 66.8 & 65.6 & 0.3 & 61.3 & 32.5 & 0.1 \\
    & \((t,t,t)\) & 67.4 & 66.2 & 1.5 & 61.9 & 35.3 & 0.1 \\
  \bottomrule
\end{tabular*}
\caption{Future-pathway masking and future-value Gaussian corruption on
LIBERO-Plus (success rates \%, 10,030 episodes per cell). M.\ obs / M.\ fut
mask action-query keys; \(\lambda \in \{0.5,0.9,1.0\}\) corrupts only future
values while keeping future access intact.}
\label{tab:visibility-intervention}
\end{table}

Together with the matched Action-only reference in Table~\ref{tab:libero-plus},
these interventions establish acute dependence of trained Joint and IDM
policies on both the future-token pathway and its learned value
representations: predicted futures serve as the visual interface through which
both paradigms sustain OOD performance. The small observation-mask drops are
consistent with observation information reaching the action stream indirectly
because the observation still conditions upstream future generation. Because
future prediction accuracy is not independently varied, these controls
establish representation dependence rather than isolating prediction accuracy
as the sole causal driver.

\begin{figure}[t]
\centering
\includegraphics[width=0.98\columnwidth]{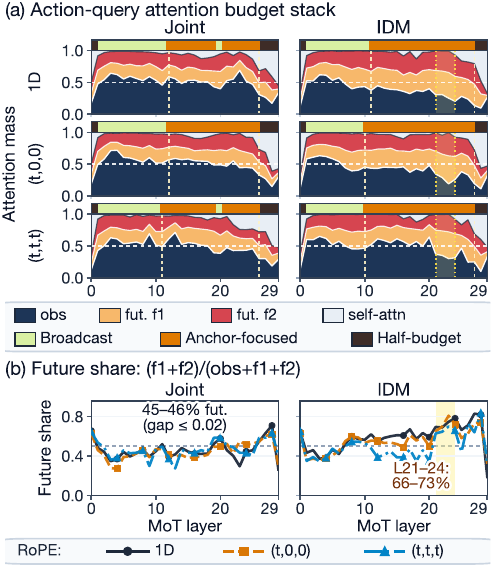}
\caption{LIBERO-Plus action-query attention budgets across Joint and IDM.
(a) Per-layer softmax mass stack across RoPE rows; top strips reuse
Figure~\ref{fig:layer-pattern}b layer regimes (Action-only is omitted as its
visual budget contains only \(\mathrm{obs}\)). (b) Future share of the visual
budget, overlaying 1D, \((t,0,0)\), and \((t,t,t)\) curves.}
\label{fig:attention-budget}
\end{figure}

\paragraph{Do the models ignore the observation?}
The masking asymmetry could have a trivial explanation if Joint and IDM simply
assigned little attention to observation tokens.
Figure~\ref{fig:attention-budget}a shows that this is not the case. We define
each frame's attention budget as the action-query softmax mass assigned to its
tokens, and define future share as
\((\mathrm{f1}+\mathrm{f2})/(\mathrm{obs}+\mathrm{f1}+\mathrm{f2})\)
(Figure~\ref{fig:attention-budget}b). In the anchor-focused band, Joint
allocates 0.475--0.503 of its total attention to the observation and
0.409--0.429 to future tokens across the three RoPE variants. The observation
therefore receives slightly more raw attention than the future, so Joint clearly
reads both streams in parallel. IDM becomes future-dominant only in late focused
layers: at L21--24, its future share reaches 72.8\%, 71.9\%, and 65.8\% for 1D,
\((t,0,0)\), and \((t,t,t)\), respectively, while the total visual budget
remains approximately 0.94; the observation still retains 27--34\% of the visual
budget.

Thus, neither paradigm ignores the observation: both assign it substantial
attention mass, yet fail only when future tokens are masked. Attention mass
alone therefore does not measure functional importance—while Joint reads
observation and noisy futures in parallel and late IDM layers primarily read
denoised futures, the future pathway remains indispensable in both.

\paragraph{What does Action RoPE change?}
RoPE changes this group-level allocation much less than the conditioning
paradigm (Figure~\ref{fig:attention-budget}b). Joint's future budget remains
within a 0.02 range across RoPE variants, and every IDM variant exhibits the
same late future-dominant transition. The magnitude does
not track performance: Joint \((t,0,0)\) and \((t,t,t)\) have similar future
budgets despite their 5.0-point LIBERO-Plus gap, while IDM \((t,t,t)\) has the
lowest L21--24 future share but the best score. Together with the spatial
fingerprints in Figure~\ref{fig:layer-pattern}c--d, this separates two effects:
the conditioning paradigm controls whether future readout is balanced or late-dominant,
whereas Action RoPE primarily reorganizes \emph{where} that visual budget lands.
In Joint, balanced parallel readout continuously exposes noisy future queries to
the spatial prior—aligning with why \((t,t,t)\)'s fixed table-edge lock favors
i.i.d.\ LIBERO yet degrades under LIBERO-Plus shifts relative to \((t,0,0)\)'s
\((0,0)\) observation sink and dispersed noisy-future readout. IDM is less
sensitive because its late layers read predominantly from already denoised
futures whose content tracks remain stable across RoPE variants.

\paragraph{Cross-modal vs.\ intra-action RoPE.}
To separate action--action (AA) from action--video (AV) effects at fixed
\((t,t,t)\) checkpoints on LIBERO (2,000 episodes), reverting only AA RoPE to
1D leaves Joint and IDM virtually unchanged (+0.1 and +0.3 pp), whereas
reverting only AV RoPE collapses success by 66.7 and 66.3 pp (to 31.8\% and
32.3\%). Thus, within trained checkpoints, functional dependence lies in
cross-modal AV alignment rather than intra-action 3D RoPE.

\subsection{When Training Includes Heavy Domain Randomization}

RoboTwin 2.0 provides a complementary setting in which heavy domain
randomization during training (25,000 randomized vs.\ 2,500 clean trajectories)
covers much of the test-time visual variation. Consistent with this broader
training coverage, future-aware paradigms show a much smaller advantage over
the action-only paradigm (91.8) than on zero-shot LIBERO-Plus, indicating that
the benefit of future imagination depends on whether visual variation is
encountered zero-shot or covered during training.

At the same time, shared 3D Action RoPE continues to outperform 1D RoPE across
all 50 tasks for both Joint and IDM (Table~\ref{tab:robotwin}). In Joint,
because randomized training prevents overfitting to a single static layout,
\((t,t,t)\) no longer degrades below 1D as on zero-shot LIBERO-Plus:
\((t,0,0)\) and \((t,t,t)\) raise the 50-task average over 1D (90.6) by 1.7
and 1.3 points to 92.3 and 91.9, respectively, with larger gains on the
randomized split (+2.24 and +1.76) than on clean (+1.22 and +0.86). Notably,
Joint \((t,0,0)\) reaches 92.06 clean and 92.56 randomized, achieving the
highest overall average in Table~\ref{tab:robotwin} even without embodiment
pretraining. For IDM, \((t,0,0)\) and \((t,t,t)\) achieve nearly identical
averages (92.12 vs.\ 92.09), both improving over 1D (91.3) by 0.8 points.

\begin{table}[t]
\centering
\small
\setlength{\tabcolsep}{1.5pt}
\begin{tabular*}{\columnwidth}{@{\extracolsep{\fill}}llcrrr@{}}
  \toprule
  Paradigm & RoPE & Emb. PT. & Clean & Rand. & Avg. \\
  \midrule
  \multicolumn{6}{l}{\textit{Prior policies}} \\
  \multicolumn{2}{l}{$\pi_0$}                 & Yes & 65.92 & 58.40 & 62.2 \\
  \multicolumn{2}{l}{$\pi_{0.5}$}             & Yes & 82.74 & 76.76 & 79.8 \\
  \multicolumn{2}{l}{Motus}                   & Yes & 88.66 & 87.02 & 87.8 \\
  \multicolumn{2}{l}{Motus from WAN2.2}       & No  & 77.56 & 77.00 & 77.3 \\
  \multicolumn{2}{l}{LingBot-VA}              & Yes & \textbf{92.90} & 91.50 & 92.2 \\
  \multicolumn{2}{l}{LingBot-VA from WAN2.2}  & No  & 80.60 & --    & 80.6 \\
  \multicolumn{2}{l}{X-WAM}                   & Yes & 89.80 & 90.70 & 90.3 \\
  \midrule
  \multicolumn{6}{l}{\textit{Fast-WAM variants}} \\
  Action & 1D          & No & 91.88 & 91.78 & 91.8 \\
  \addlinespace
  \multirow{3}{*}{Joint}
    & 1D          & No & 90.84 & 90.32 & 90.6 \\
    & \((t,0,0)\) & No & \underline{92.06} & \underline{\textbf{92.56}} & \underline{\textbf{92.3}} \\
    & \((t,t,t)\) & No & 91.70 & 92.08 & 91.9 \\
  \addlinespace
  \multirow{3}{*}{IDM}
    & 1D          & No & 91.16 & 91.34 & 91.3 \\
    & \((t,0,0)\) & No & 91.70 & \underline{92.54} & \underline{92.1} \\
    & \((t,t,t)\) & No & \underline{92.16} & 92.02 & \underline{92.1} \\
  \bottomrule
\end{tabular*}
\caption{RoboTwin 2.0 success rates (\%). ``Emb. PT.'' denotes embodiment
pretraining. \textbf{Bold}: column best; \underline{underline}: best within each
multi-RoPE Fast-WAM paradigm (ties marked).}
\label{tab:robotwin}
\end{table}

\subsection{Inference Latency}
On an RTX 5090 D (BF16, \(224\times448\), 10 denoising steps), generating a
32-step action chunk takes 191.5, 431.0, and 493.9 ms for Action-only, Joint,
and IDM with 1D RoPE, while 3D Action RoPE changes runtime by \(<2\) ms. Joint
and IDM thus trade \(2.3\times\) and \(2.6\times\) latency for OOD robustness,
whereas 3D Action RoPE adds virtually no overhead.

\section{Limitations and Future Work}
Our evidence is limited to a Fast-WAM/WAN-style backbone and simulated
benchmarks. Transfer to other WAM architectures and real robots, isolating the
causal effect of future-prediction accuracy itself, reducing the
\(2.3\times\)--\(2.6\times\) latency overhead of future-aware paradigms, and
exploring learned or scaled Action RoPE coordinates remain open.

\section{Conclusion}
Joint and IDM conditioning paradigms substantially improve zero-shot OOD
robustness over Action-only on LIBERO-Plus, and test-time masking and Gaussian
value corruption establish functional dependence on predicted futures and their
learned value representations. While RoPE choices differ little on i.i.d.\
LIBERO, shared 3D Action RoPE benefits future-aware paradigms under distribution
shift and domain-randomized training: temporal-only \((t,0,0)\) gives Joint its
strongest OOD robustness on LIBERO-Plus whereas IDM remains stable across RoPEs,
and both 3D variants outperform 1D on RoboTwin 2.0. Depthwise attention analysis
further separates the two axes—paradigm governing future readout and RoPE
shaping spatial attention—confirming that attention mass and functional
dependence are distinct.

\section*{Acknowledgments}
We thank our colleagues at Ant Group for helpful discussions and infrastructure
support. Tinghe Ding coordinated the project and led the experimental planning.

\bibliography{refs}

\end{document}